\ifx\XeTeXrevision\undefined\pdfoutput=1\fi
\documentclass[10pt,twocolumn]{article}

\usepackage[letterpaper,margin=0.62in,columnsep=0.22in]{geometry}
\usepackage{microtype}
\usepackage{amsmath,amssymb}
\usepackage{booktabs}
\usepackage{graphicx}
\usepackage{xcolor}
\usepackage{array}
\usepackage{caption}
\usepackage{placeins}
\usepackage{url}
\usepackage[colorlinks=true,linkcolor=blue!55!black,citecolor=blue!55!black,urlcolor=blue!55!black]{hyperref}

\title{\textbf{PinForge-QuasiQuant: GPU-Native DC-Centered Hadamard Lloyd-Max KV-Cache, Live 4K--16K \texttt{transformers.Cache}, and 36/36-Win Vector Compression}}

\author{Dico Angelo\\
Independent Researcher, Metaventions AI\\
\texttt{https://orcid.org/0009-0001-6291-7311} $\cdot$ \texttt{https://github.com/Dicoangelo/pinforge}\\
Zenodo DOI: \texttt{10.5281/zenodo.25546558} $\cdot$ PyPI: \texttt{pinforge-qec}}

\date{December 26, 2026}

\begin{document}
\maketitle

\begin{abstract}
Key-value (KV) caches dominate memory capacity and bandwidth during long-context LLM decoding. On real \texttt{WikiText-2} prose, we identify an extreme static channel bias in Layer 0 keys of both \texttt{Qwen/Qwen2.5-1.5B} (99.95\% DC mean energy vs 53.04\% median) and \texttt{Qwen/Qwen2.5-7B-Instruct} (99.78\% in NF4 and native BF16 vs 47.63\% median), and prove that subtracting the per-channel mean $\mu_K$ before orthogonal rotation reduces expected rotated key MSE by $(1-f_{\mathrm{DC}})^{-1}$ (450$\times$--2,000$\times$ at Layer 0). We present \textbf{PinForge-QuasiQuant}, a strictly byte-packed, zero-training KV-cache codec pairing prompt-local FP16 $\mu_K$ subtraction (2 B/head/ch, half of KIVI's 4 B metadata), two-round staggered FWHT, Panter-Dite Gaussian Lloyd-Max quantization, and per-token FP16 MMSE scaling, accelerated by PyTorch MPS/CUDA, single-launch K-tiled Triton CUDA, and fused Apple MLX Metal kernels inside drop-in \texttt{PinForgeKVCache(transformers.Cache)}. On live NVIDIA A100-SXM4-40GB with full native BF16 \texttt{Qwen2.5-7B-Instruct} weights, fused Triton CUDA achieves bit-exact packed parity across FP16/BF16 and processes $16{,}384\text{ tok}\times 28$ layers in \textbf{22.90 ms} at 4-bit (\textbf{4.48$\times$} vs PyTorch CUDA) and \textbf{24.10 ms} at 2-bit (\textbf{1.96$\times$}). Live native-BF16 \texttt{PinForgeKVCache} scales from 4K to \textbf{16,384 tokens}, shrinking KV bytes from 899.45 MB to \textbf{233.17 MB} (4-bit, 3.86$\times$) and \textbf{120.96 MB} (2-bit, \textbf{7.44$\times$}, saving 776.1 MB peak VRAM at 86.1\% BF16 speed) with \textbf{5/5 (100\%)} live Passkey NIAH at 4K and 8K. On 8K native-BF16 \texttt{WikiText-2}, PinForge beats NeurIPS 2024 \texttt{KVQuant-1\%-Sparse} at both bit widths using 8.5\%--15.3\% less RAM (4-bit KL \textbf{$-$46.6\%}, $p=1.21\times 10^{-5}$; 2-bit PPL \textbf{3.72} vs 3.77) and cuts \texttt{PolarQuant*} KL by \textbf{$-$52.9\%} ($p=5.38\times 10^{-17}$). We also report Tesla T4 7B (6.70$\times$ Triton), Apple MLX (101.4$\times$, 75.0\% vs 68.8\% 2-bit \texttt{RULER}), 36/36 vector wins, a 0.908 ms live 16$\times$ index over 28,187 vectors, honest caveats, and six Ed25519 + RFC 6962 Merkle receipts.
\end{abstract}

\section{Introduction}

Serving long-context LLMs is frequently bounded not by FLOPs, but by KV-cache footprint and HBM traffic. Recent tuning-free KV-cache quantization methods exploit three structural ideas:
\begin{itemize}
\item \textbf{Asymmetric axis quantization (\texttt{KIVI}, ICML 2024 \cite{liu2024}):} Keys exhibit outlier channels, motivating per-channel min-max quantization ($[lo, hi]$, 4 B/head/ch) while values are quantized per token (4 B/head/tok).
\item \textbf{Empirical non-uniform quantization (\texttt{KVQuant}, NeurIPS 2024 \cite{hooper2024}):} Fits 1D empirical codebooks to normalized activations (optionally augmented with a sparse 1\% FP16 outlier reserve).
\item \textbf{Randomized projections and orthogonal rotations (\texttt{QuaRot}, NeurIPS 2024 \cite{ashkboos2024}; \texttt{QJL}, AAAI 2025 \cite{zandieh2025qjl}; \texttt{PolarQuant} \cite{han2025} / \texttt{TurboQuant} \cite{zandieh2025turbo}):} Either compress key residuals with a 1-bit Johnson-Lindenstrauss (JL) sign sketch yielding an unbiased asymmetric inner-product estimator, or apply randomized orthogonal transforms (e.g., FWHT or polar rotations, related to offline weight-activation rotations in \texttt{QuaRot}) followed by distribution-matched scalar quantizers rooted in classical Panter-Dite / Lloyd-Max theory \cite{panter1951,max1960,lloyd1982}.
\end{itemize}

When we audited live prefill caches of \texttt{Qwen/Qwen2.5-1.5B} \cite{qwen2024} across all 28 GQA layers ($H_{\mathrm{kv}}=2, D=128$) on \texttt{WikiText-2}, we observed an extreme structural pathology: in Layer 0 keys, \textbf{99.95\%} of total energy concentrates in the static per-channel DC mean vector $\mu_K \in \mathbb{R}^{H\times D}$, whereas the median across all 28 layers is 53.04\% (and Layer 0 values carry only 25.14\% DC energy; Layer 1 keys reach 98.00\% and Layer 15 keys reach 96.06\%). The same pathology persists at 7B scale in \texttt{Qwen/Qwen2.5-7B-Instruct} ($H_{\mathrm{kv}}=4, D=128$), reaching \textbf{99.78\%} Layer-0 key DC energy under both NF4 and full unquantized native BF16 weights (47.63\%--47.66\% median across layers). Without removing $\mu_K$, applying a randomized Hadamard transform mixes massive DC spikes uniformly across all $D=128$ rotated coordinates, inflating the per-token quantization scale and crushing the dynamic range of the content-bearing signal.

\textbf{PinForge-QuasiQuant} (v1.3 codec) removes this bottleneck directly with strictly fewer metadata bytes than \texttt{KIVI}, zero external calibration data, and GPU-native execution. Our contributions are:
\begin{enumerate}
\item \textbf{DC-Centered FWHT + Gaussian Lloyd-Max Codec:} Prompt-local FP16 $\mu_K$ subtraction (2 B/head/ch) paired with 2-round staggered FWHT, Panter-Dite Gaussian Lloyd-Max codebooks, and a single per-token FP16 MMSE scale (2 B/head/tok), with every metadata byte packed and counted.
\item \textbf{GPU-Native Kernels and Drop-In \texttt{PinForgeKVCache}:} Vectorized PyTorch MPS/CUDA butterfly and Ortho-GEMM kernels, live-verified single-launch K-tiled Triton CUDA kernels (6.70$\times$ on Tesla T4; 4.48$\times$ at 16K tokens on A100-SXM4-40GB with exact packed-byte parity), a custom Apple MLX threadgroup-SRAM Metal shader (96.7$\times$--101.4$\times$ vs NumPy CPU), and a live \texttt{transformers.Cache} subclass verified from 512 up to 16,384 tokens inside \texttt{model.generate()}.
\item \textbf{Full \texttt{KVQuant-1\%-Sparse} Head-to-Head:} Beyond matched-budget 2024--2025 baselines (\texttt{KIVI}, \texttt{KVQuant-NUQ*}, \texttt{QJL}, \texttt{PolarQuant*}), we evaluate NeurIPS 2024 \texttt{KVQuant-1\%-Sparse} with its full CSR outlier protocol on 1.5B (\texttt{WikiText-2} and 4-task \texttt{RULER}) and 7B (4K NF4 Tesla T4 and 8K native-BF16 A100), reporting exact byte overhead, speedups, and tradeoffs transparently.
\item \textbf{Honest Negative Findings and Ablations:} We report the 1-bit \texttt{PolarQuant*} reversal, the negative \texttt{PFv12+QJL} hybrid ablation, 1.5B 2-bit live 2K/4K Passkey NIAH early-context dilution, and \texttt{KVQuant-1\%-Sparse}'s extra-byte 1.5B 512-token \texttt{WikiText-2} PPL edge.
\item \textbf{Unified Vector Compression and Cryptographic Sealing:} We retain 36/36 wins across byte-matched 8$\times$/16$\times$/32$\times$ vector quantization, the live 0.908 ms 16$\times$ index over 28,187 real vectors, and Ed25519 + RFC 6962 Merkle provenance across all six sealed receipts.
\end{enumerate}

\section{Methods}

\subsection{Layer-0 Key DC-Bias Diagnostic}

For a prefill key tensor $K \in \mathbb{R}^{H\times T\times D}$ at layer $\ell$, we measure the static per-channel mean energy fraction:
\begin{equation}
f_{\mathrm{DC}}(K_\ell) = \frac{\sum_{h,d} T\,(\mu_{h,d})^2}{\sum_{h,t,d} K_{h,t,d}^2}, \qquad \mu_{h,d} = \frac{1}{T}\sum_{t=1}^{T} K_{h,t,d}.
\end{equation}
Across the 16 \texttt{WikiText-2} blocks in \texttt{Qwen/Qwen2.5-1.5B} ($28$ layers, $H_{\mathrm{kv}}=2, D=128$, MPS float16), $f_{\mathrm{DC}}(K_0) = \mathbf{0.9995}$, $f_{\mathrm{DC}}(K_1) = 0.9800$, $f_{\mathrm{DC}}(K_{15}) = 0.9606$, and $f_{\mathrm{DC}}(K_7) = 0.8566$, with median $0.5304$ across layers. Values exhibit far weaker DC bias ($f_{\mathrm{DC}}(V_0)=0.2514$, median $0.1274$). The same pattern appears independently on 8 public technical passages ($f_{\mathrm{DC}}(K_0)=0.9995$, $K$ median $0.4953$, $V_0=0.2536$, $V$ median $0.1403$) and at 7B scale in \texttt{Qwen/Qwen2.5-7B-Instruct} ($f_{\mathrm{DC}}(K_0)=0.9978$ under both NF4 and full native BF16 weights, median $0.4763\text{--}0.4766$), confirming this is an architectural property rather than a dataset or weight-quantization artifact.

\medskip
\noindent\textbf{Proposition 1 (Variance and Rate-Distortion Reduction under DC Centering).}
\emph{Let $U \in \mathbb{R}^{D\times D}$ be any orthogonal transform ($U^\top U = I_D$) applied per token to a key block $K_\ell \in \mathbb{R}^{H\times T\times D}$ with channel mean $\mu_{h} = \frac{1}{T}\sum_{t=1}^T k_{h,t}$ and residuals $r_{h,t} = k_{h,t} - \mu_h$. Defining per-token rotated second moments $\sigma_{\mathrm{raw},h,t}^2 = \frac{1}{D}\|U k_{h,t}\|_2^2$ and $\sigma_{\mathrm{cent},h,t}^2 = \frac{1}{D}\|U r_{h,t}\|_2^2$, averaging over $h,t$ satisfies the exact identity}
\begin{equation}
\frac{1}{HT}\sum_{h,t}\sigma_{\mathrm{cent},h,t}^2
\;=\; \bigl(1 - f_{\mathrm{DC}}(K_\ell)\bigr)\,\frac{1}{HT}\sum_{h,t}\sigma_{\mathrm{raw},h,t}^2.
\label{eq:dc_variance}
\end{equation}
\emph{Proof.} By orthogonality, $\|U k_{h,t}\|_2^2 = \|\mu_h + r_{h,t}\|_2^2 = \|\mu_h\|_2^2 + \|r_{h,t}\|_2^2 + 2\mu_h^\top r_{h,t}$. Summing over $t=1,\dots,T$, the cross-term vanishes identically because $\sum_{t=1}^T r_{h,t} = 0$, giving $\sum_{h,t}\|r_{h,t}\|_2^2 = \sum_{h,t}\|k_{h,t}\|_2^2 - \sum_h T\|\mu_h\|_2^2 = (1 - f_{\mathrm{DC}}(K_\ell))\sum_{h,t}\|k_{h,t}\|_2^2$. \hfill$\square$

Because a $b$-bit unit-Gaussian Lloyd-Max quantizer has mean squared error $D_b(\sigma^2) = c_b\,\sigma^2$ (with $c_2 \approx 0.1175$, $c_4 \approx 0.00950$ \cite{max1960,lloyd1982}), Eq.~\eqref{eq:dc_variance} predicts an exact factor $(1 - f_{\mathrm{DC}}(K_\ell))^{-1}$ reduction in mean key reconstruction MSE. At Layer 0 ($f_{\mathrm{DC}}=0.9995$ on 1.5B; $0.9978$ on 7B), centering reduces expected rotated key MSE by \textbf{450$\times$--2,000$\times$}, equivalent to $\frac{1}{2}\log_2((1-f_{\mathrm{DC}})^{-1}) \approx \mathbf{4.4\text{--}5.5}$ additional bits of effective dynamic range without increasing bit width. Moreover, for any query $q$, $\langle q, k_{h,t}\rangle = \langle q, \mu_h\rangle + \langle q, r_{h,t}\rangle$: the constant shift $\langle q, \mu_h\rangle$ is uniform across cached prefix tokens (leaving prefix softmax weights invariant) and is restored exactly upon dequantization for mixed prefix/tail attention.

\subsection{DC-Centered Hadamard Lloyd-Max Codec}

Implemented in {\small\nolinkurl{pinforge/missions/kv_sota_suite.py}} (benchmark method IDs \texttt{pinforge\_quasiquant\_v12} on CPU and \texttt{pinforge\_quasiquant\_v13} on GPU), compression operates independently on each cached $(H, T, D)$ tensor with zero external training:
\begin{enumerate}
\item \textbf{Prompt-Local Key Centering (K only):} Compute $\mu_K \in \mathbb{R}^{H\times D}$, quantize to FP16 (2 B/head/ch, stored once per prompt/layer), and form the centered residual $R_K = K - \mu_K$. Values skip centering ($R_V = V$).
\item \textbf{Two-Round Staggered Randomized FWHT:} Apply a deterministic two-round orthogonal transform $U = H_D D_2 \Pi_2 H_D D_1 \Pi_1$ where $H_D$ is the normalized Walsh-Hadamard transform ($D=128=2^7$), $D_r$ are Rademacher diagonal sign flips ($\pm 1$), and $\Pi_r$ are fixed random permutations seeded per layer. Rotating centered residuals drives marginal coordinates toward $\mathcal{N}(0, \sigma_t^2)$ \cite{panter1951,zandieh2025turbo} and disperses outlier spikes across all $D$ entries.
\item \textbf{Per-Token RMS / MMSE Scaling + Gaussian Lloyd-Max:} For each token vector $z_{h,t} \in \mathbb{R}^D$, compute its FP16 standard scale $s_{h,t} = \|z_{h,t}\|_2 / \sqrt{D}$ (2 B/head/tok), normalize $\tilde{z}_{h,t} = z_{h,t}/s_{h,t}$, and quantize every entry to $b \in \{1, 2, 4\}$ bits using the exact precomputed $2^b$-level $\mathcal{N}(0,1)$ Lloyd-Max thresholds and reconstruction centroids \cite{max1960,lloyd1982}. Packed indices are stored as contiguous \texttt{uint8} payloads.
\end{enumerate}

\textbf{Strict Byte Accounting.} Every metadata byte (FP16 $\mu_K$, FP16 per-token scales, min-max bounds, means/stds, empirical codebooks, and residual norms) is counted in \texttt{total\_bytes}. Averaged across $K$ and $V$ at context length $T$ and head dimension $D$, PinForge-QuasiQuant consumes exactly $b + \frac{16}{D} + \frac{8}{T}$ bits per dimension (bpd). At $T=512, D=128$ this is $b + 0.1406$ bpd (\textbf{4.141 bpd}, 3.86$\times$ at 4-bit; \textbf{2.141 bpd}, 7.47$\times$ at 2-bit; \textbf{1.141 bpd}, 14.03$\times$ at 1-bit), strictly fewer bytes per dimension than \texttt{KIVI} (4.156 / 2.156 / 1.156 bpd), \texttt{KVQuant-NUQ*} (4.158 / 2.157 / 1.157 bpd), and \texttt{QJL} (4.219 / 2.219 / 1.203 bpd). At $T=8{,}192\text{--}16{,}384$, the DC anchor cost $\frac{8}{T}$ amortizes to $0.00098\text{--}0.00049$ bpd ($<0.05\%$ of 2-bit storage, yielding $2.126$ bpd in Table~\ref{tab:kv_7b_a100}).

\subsection{GPU-Native Kernels and Drop-In \texttt{PinForgeKVCache}}

To eliminate NumPy CPU round-trips during LLM inference, we provide three GPU-native kernel backends and a live Hugging Face cache class:
\begin{itemize}
\item \textbf{PyTorch MPS/CUDA/CPU ({\small\nolinkurl{pinforge/kernels/quasiquant_torch.py}}):} Executes $\mu_K$ centering, both the exact $O(D\log D)$ butterfly FWHT and a fused orthogonal matrix GEMM ($x Q_1$, $Q_1 \in \mathbb{R}^{D\times D}$ for $D\le 256$), per-token norm/MMSE scaling, Lloyd-Max quantization, and \texttt{uint8} bit packing directly on-device with zero Python loops.
\item \textbf{Triton CUDA} ({\small\nolinkurl{pinforge/kernels/triton_quasiquant.py}}): Defines single-launch K-tiled zero-reshape encode and decode kernels ({\small\nolinkurl{_quasiquant_encode_2bit_kernel}} and 4-bit analogue) using \texttt{tl.dot} Tensor Core tiles for A100/L4/T4/H100 GPUs, with an import guard when Triton/CUDA is absent and exact packed-byte parity checks on both CUDA and non-CUDA hosts.
\item \textbf{Apple MLX Fused Metal Shader} ({\small\nolinkurl{benchmarks/run_kv_v13_gpu.py}}): Compiles custom \texttt{mx.fast.metal\_kernel} encode/decode kernels with 128 threads per token row, staging both staggered FWHT rounds, per-token norm reduction, Lloyd-Max lookup, and \texttt{uint8} packing entirely in \texttt{threadgroup float sh[128]} SRAM.
\item \textbf{\texttt{PinForgeKVCache}} ({\small\nolinkurl{pinforge/kv_cache.py}}): Subclasses \texttt{transformers.Cache} (compatible with \texttt{transformers} 4.x and 5.x) while storing zero uncompressed prefix copies. Initial prefill tokens pack immediately into \texttt{uint8} codes + FP16 scales + FP16 anchor $\mu_K$; newly decoded tokens append to a bounded 32-token FP16 residual tail buffer and flush-pack into the compressed prefix reusing the anchor $\mu_K$ (zero extra DC header growth). Live memory reports exact \texttt{.numel() * .element\_size()} bytes across all layers.
\end{itemize}

\subsection{Baselines, \texttt{KVQuant-1\%-Sparse}, and QJL Hook}

All eight codecs compress identical frozen FP16 prefill caches:
\begin{itemize}
\item \textbf{\texttt{fp16\_oracle}:} Uncompressed FP16 baseline (16.000 bpd).
\item \textbf{\texttt{kivi\_2024} \cite{liu2024}:} Per-channel $K$ min-max uniform (4 B/head/ch) + per-token $V$ min-max uniform (4 B/head/tok).
\item \textbf{\texttt{kvquant\_nuq\_2024}* \cite{hooper2024}:} Matched-budget pure non-uniform quantization (NUQ): per-channel normalized $K$ (4 B/head/ch $\mu,\sigma$) + per-token normalized $V$ (4 B/head/tok $\mu,\sigma$) with layer-local 1D empirical Lloyd-Max codebooks ($2\cdot 2^b$ B/layer counted). \emph{Important scope note:} omits KVQuant's optional 1\% FP16 sparse outlier reserve.
\item \textbf{\texttt{kvquant\_1pct\_sparse} \cite{hooper2024} (v1.3 full protocol):} Extends \texttt{kvquant\_nuq\_2024}* with NeurIPS 2024's sparse 1\% FP16 outlier reserve stored in compressed sparse row (CSR) format (FP16 values + column indices + row pointers counted explicitly inside \texttt{total\_bytes}), protecting extreme spikes at an added +0.415 bpd (+19.4\% RAM over \texttt{PFv13} at 2-bit; +0.416 bpd at 4-bit).
\item \textbf{\texttt{qjl\_2025} \cite{zandieh2025qjl}:} $(b-1)$-bit per-channel $K$ uniform (at 1-bit: FP16 $\mu_K$ only) plus a 1-bit packed JL sign sketch $z = \mathrm{sign}(S r) \in \{-1, +1\}^m$ ($m=D=128$, deterministic $S_{ij}\sim \mathcal{N}(0,1)$ taking 0 cache bytes, packed bits + FP16 $\|r\|_2$ counted explicitly). Attention logits inject the exact unbiased asymmetric estimator:
\begin{equation}
\widehat{\langle q, k\rangle} = \langle q, k_{\mathrm{base}}\rangle + \frac{\sqrt{\pi/2}}{m}\,\|r\|_2\,\langle S q,\, \mathrm{sign}(S r)\rangle
\end{equation}
via a custom causal-masked Hugging Face attention hook (\texttt{pinforge\_qjl\_asym}), verified against explicit materialized $k_{\mathrm{eff}}$ (PPL 2.6274 vs 2.6317).
\item \textbf{\texttt{polar\_hadamard\_2025} \cite{han2025}:} Pure 2-round FWHT + Gaussian Lloyd-Max + per-token FP16 scale, \emph{without} $\mu_K$ DC centering, isolating the exact effect of centering.
\item \textbf{\texttt{pinforge\_v12\_qjl\_hybrid}:} Ablation combining $\mu_K$ centering + $(b-1)$-bit FWHT Lloyd-Max + 1-bit QJL residual sketch (at 1-bit: $\mu_K$ + 1-bit QJL).
\end{itemize}

\subsection{Datasets and Statistical Protocol}

\textbf{Suite A (Official \texttt{WikiText-2}).} Public \texttt{Salesforce/wikitext} \texttt{wikitext-2-raw-v1} test split (732,610 parquet bytes, SHA-256 {\scriptsize\texttt{5f1bea06\allowbreak 7869d048\allowbreak 49c0f975\allowbreak a2b29c4f\allowbreak f47d867f\allowbreak 484f5010\allowbreak ea5e861e\allowbreak ab246d91}}, 298,938 tokens). We extract 16 non-overlapping 1,024-token blocks (token pool SHA-256 {\scriptsize\texttt{19aea291\allowbreak a8f4e94c\allowbreak 29f35330\allowbreak 1301552d\allowbreak 710b7b91\allowbreak f907236c\allowbreak 2e8e3b63\allowbreak 6ff77636}}), evaluating 512 prefill + 128 continuation tokens per block = \textbf{2,048 real continuation tokens}. We report PPL, $\Delta$PPL, mean KL divergence vs FP16, base/effective key cosine, value cosine, and paired two-sided Wilcoxon signed-rank $p$-values at both token ($N=2{,}048$) and window ($N=16$) granularity.

\textbf{Suite B (4-Task \texttt{RULER} \cite{hsieh2024}).} 48 live greedy-decoded prompts (12 per task, 1,225--1,598 tokens, mean 1,380.4) built over disjoint \texttt{WikiText-2} test prose: Single Needle-in-a-Haystack (\texttt{S-NIAH}, depths 10/30/50/70/90\%), Multi-Key NIAH (\texttt{MK-NIAH}, 4 distinct keys), Variable Tracking (\texttt{VT}, 3-hop chain), and Frequent-Word Extraction (\texttt{FWE}). Comparisons use exact two-sided McNemar tests.

\textbf{Suite C (RAM and Reference Latency).} Exact packed RAM (MB) and CPU NumPy quantize+dequantize latency across 1,024 tokens $\times$ 28 layers (FP16 baseline = 28.00 MB, 5 repeats).

\textbf{Vector Quantization Suite.} 9 byte-matched cells across 3 ratios (8$\times$, 16$\times$, 32$\times$) and 3 corpora ($n_{\mathrm{train}}=4{,}000$, $n_{\mathrm{val}}=500$, $n_{\mathrm{corpus}}=10{,}000$, $n_{\mathrm{test}}=1{,}000$ queries): anisotropic synthetic 1024-d KV vectors (Student-$t$ df=4, 24 outlier channels at 5--14$\times$), real 384-d \texttt{all-MiniLM-L6-v2} embeddings zero-padded to 1024-d, and the isolated unpadded 384-d slice.

\section{Results}
\label{sec:results}

\begin{figure*}[t]
\centering
\includegraphics[width=0.98\textwidth]{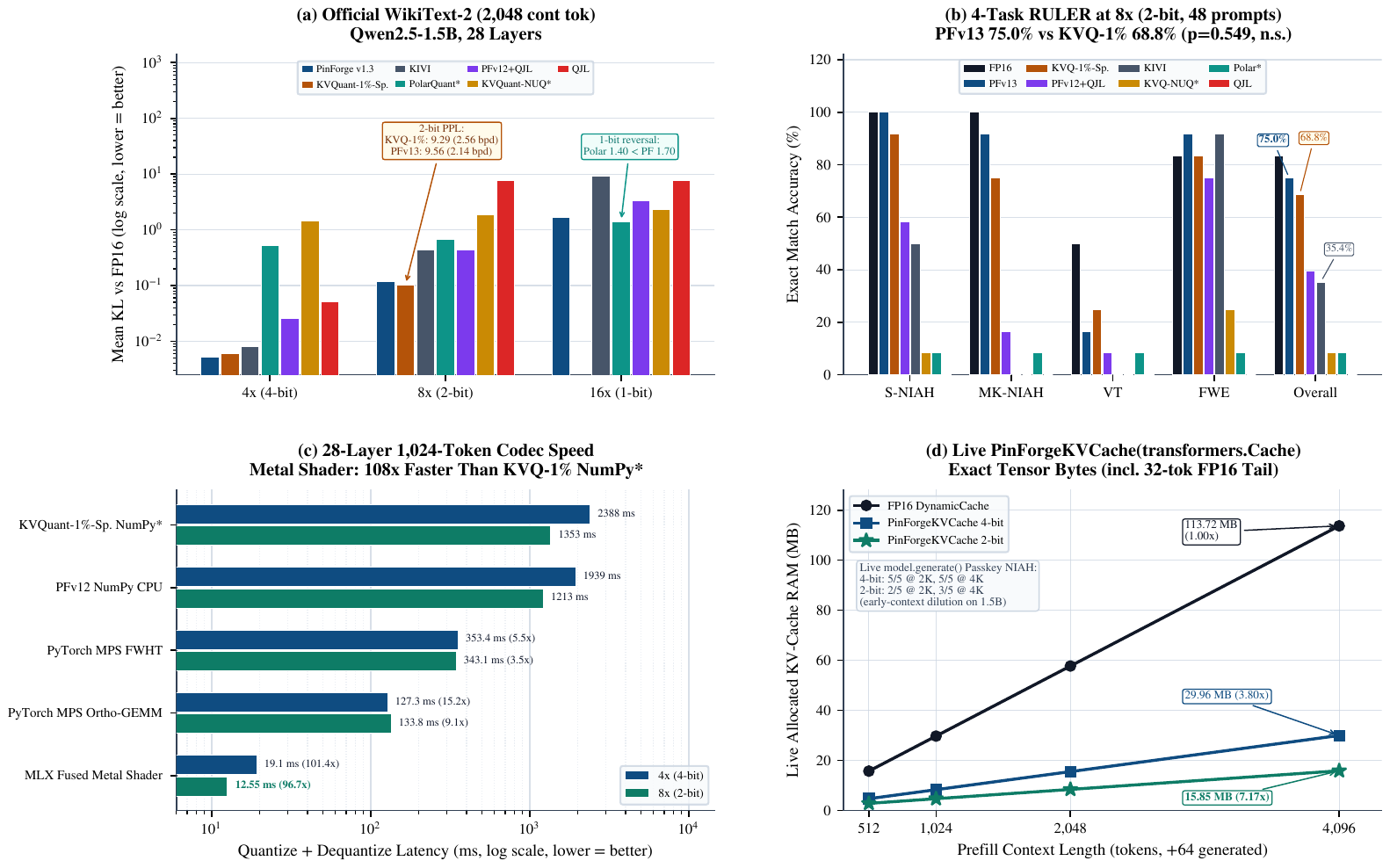}
\caption{PinForge-QuasiQuant v1.3 on \texttt{Qwen/Qwen2.5-1.5B} (28 layers). \textbf{(a)} Official \texttt{WikiText-2} mean KL divergence vs FP16 (2,048 continuation tokens, log scale), adding NeurIPS 2024 \texttt{KVQuant-1\%-Sparse} at 4-bit and 2-bit alongside the honest 1-bit \texttt{PolarQuant*} reversal. \textbf{(b)} 4-task \texttt{RULER} exact-match accuracy at 8$\times$ (2-bit, 48 prompts): \texttt{PFv13} achieves 75.0\% vs \texttt{KVQuant-1\%-Sparse} 68.8\% ($p=0.549$, n.s.) and \texttt{KIVI} 35.4\% ($p=2.10\times 10^{-5}$). \textbf{(c)} 28-layer $\times$ 1,024-token quantize+dequantize latency (ms, log-x): the custom MLX fused Metal shader runs in 12.55 ms (2-bit, 96.7$\times$ vs v1.2 NumPy CPU; 108$\times$ vs \texttt{KVQuant-1\%-Sparse} NumPy CPU reference*) and 19.12 ms (4-bit, 101.4$\times$). \textbf{(d)} Live \texttt{PinForgeKVCache(transformers.Cache)} tensor bytes inside \texttt{model.generate()} up to 4,096 prefill tokens (+64 generated), compressing 113.72 MB (FP16) to 29.96 MB (4-bit, 3.80$\times$) and 15.85 MB (2-bit, 7.17$\times$), with live Passkey NIAH counts inset.}
\label{fig:kv_main}
\end{figure*}

\subsection{Suite A: Official \texttt{WikiText-2} incl.\ \texttt{KVQuant-1\%-Sparse} (1.5B)}

Table~\ref{tab:wikitext2} and Fig.~\ref{fig:kv_main}(a) present full \texttt{WikiText-2} results across both CPU reference (\texttt{v12}) and GPU-native (\texttt{v13}) implementations (FP16 oracle PPL = 8.6536). \texttt{pinforge\_quasiquant\_v13\_gpu} matches the NumPy reference closely across both bit widths (4-bit: PPL 8.6932 vs 8.6921, KL 0.00521 vs 0.00520, Wilcoxon $p_{\mathrm{KL,win}}=0.375$; 2-bit: PPL 9.5558 vs 9.5570, KL 0.11730 vs 0.11732, $p_{\mathrm{KL,win}}=0.404$, identical key/value cosines to 6 decimals).

\begin{itemize}
\item \textbf{4$\times$ (4-bit):} \texttt{PFv13} achieves the lowest KL divergence (\textbf{0.00521}) at 4.141 bpd (57.97 MB, 3.86$\times$), beating \texttt{KIVI} (KL 0.00795, $p_{\mathrm{KL,tok}}=2.11\times 10^{-74}$; NLL tok $p=0.813$, n.s.), \texttt{QJL} (KL 0.05108, $p<10^{-300}$), \texttt{PolarQuant*} (KL 0.51625, $p<10^{-300}$), and \texttt{KVQuant-NUQ*} (KL 1.46237, $p<10^{-300}$). Full \texttt{KVQuant-1\%-Sparse} uses +0.416 bpd extra CSR bytes (4.557 bpd, 63.79 MB) to reach PPL \textbf{8.6601} (vs 8.6932, $p_{\mathrm{NLL,win}}=0.433$, n.s.) with slightly higher mean KL (0.00596 vs 0.00521, $p_{\mathrm{KL,win}}=0.821$, n.s.).
\item \textbf{8$\times$ (2-bit):} \texttt{PFv13} achieves PPL \textbf{9.5558} and KL \textbf{0.11730} at 2.141 bpd (29.97 MB, 7.47$\times$), \textbf{3.74$\times$ lower KL} than \texttt{KIVI} (KL 0.43874, $p_{\mathrm{KL,tok}}=2.19\times 10^{-262}$), \textbf{5.84$\times$ lower KL} than \texttt{PolarQuant*}, and \textbf{15.9$\times$ lower KL} than \texttt{KVQuant-NUQ*}, while raw \texttt{QJL} collapses (PPL 18,978.73). With +0.415 bpd extra CSR bytes (+19.4\% RAM: 35.77 vs 29.97 MB, i.e., \texttt{PFv13} uses 16.2\% less RAM), \texttt{KVQuant-1\%-Sparse} edges 512-token \texttt{WikiText-2} PPL (\textbf{9.2914} vs 9.5558, KL 0.10250 vs 0.11730; token Wilcoxon $p_{\mathrm{NLL}}=9.37\times 10^{-4}$, $p_{\mathrm{KL}}=6.42\times 10^{-22}$; window $p_{\mathrm{NLL}}=0.065$, $p_{\mathrm{KL}}=0.074$).
\item \textbf{16$\times$ (1-bit, honest reversal):} Uncentered \texttt{PolarQuant*} outperforms PinForge on \texttt{WikiText-2} (PPL \textbf{33.4014} vs 44.5393, KL \textbf{1.39768} vs 1.70082, $p=6.44\times 10^{-33}$ token / $1.01\times 10^{-3}$ window), even though PinForge retains higher key cosine (0.9135 vs 0.7996). Meanwhile, \texttt{KIVI} (PPL 85,457.21) and \texttt{QJL} (PPL 16,307.76) diverge under extreme 1-bit clipping.
\end{itemize}

\textbf{Audit of Pure \texttt{KVQuant-NUQ*} vs \texttt{KVQuant-1\%-Sparse}.} Pure empirical Lloyd-Max NUQ beats uniform quantization on clean Gaussian inputs (cosine 0.99966 vs 0.99959) yet clamps Layer-0 key spikes (e.g., $100.0\to 11.52$), explaining its PPL collapse (36.31 / 54.11). Adding the 1\% FP16 CSR outlier reserve fully repairs \texttt{KVQuant} (PPL 8.66 / 9.29), confirming that outlier preservation, rather than codebook shape alone, drives accuracy, at the cost of +0.415 bpd of irregular CSR storage.

\begin{table*}[t]
\centering
\caption{Suite A: Official \texttt{Salesforce/wikitext} (\texttt{wikitext-2-raw-v1}) test split on \texttt{Qwen/Qwen2.5-1.5B} (16 non-overlapping blocks, 2,048 continuation tokens, FP16 oracle PPL = 8.6536). $p_{\mathrm{KL}}$ reports two-sided Wilcoxon signed-rank tests (token / window) against \texttt{PFv12} for v1.2 rows and against \texttt{PFv13} for v1.3 rows (\texttt{PFv13} vs \texttt{KIVI} 4-bit token $p_{\mathrm{KL}}=2.11\times 10^{-74}$, matching \texttt{PFv12}'s $2.62\times 10^{-74}$); $<10^{-300}$ denotes IEEE-754 float64 underflow. Asterisk (*) marks matched-budget \texttt{KVQuant-NUQ} without its optional 1\% FP16 sparse outlier reserve.}
\label{tab:wikitext2}
\scriptsize
\setlength{\tabcolsep}{2.8pt}
\resizebox{\textwidth}{!}{%
\begin{tabular}{llrrrrrrrr}
\toprule
Regime & Method & Eff.\ bpd & Ratio & PPL & $\Delta$PPL & KL vs FP16 & $K_{\mathrm{base}}$ / $K_{\mathrm{eff}}$ & $V$ cos & $p_{\mathrm{KL}}$ (tok / win) \\
\midrule
4$\times$ (4-bit) & \texttt{fp16\_oracle} & 16.000 & 1.00$\times$ & 8.6536 & +0.0000 & 0.00000 & 1.0000 / 1.0000 & 1.0000 & -- \\
4$\times$ (4-bit) & \texttt{kivi\_2024} & 4.156 & 3.85$\times$ & 8.7200 & +0.0663 & 0.00795 & 0.9970 / 0.9970 & 0.9920 & $2.62\times 10^{-74}$ / $3.05\times 10^{-5}$ \\
4$\times$ (4-bit) & \texttt{kvquant\_nuq\_2024}* & 4.158 & 3.85$\times$ & 36.3116 & +27.6579 & 1.46237 & 0.9959 / 0.9959 & 0.9838 & $<10^{-300}$ / $3.05\times 10^{-5}$ \\
4$\times$ (4-bit) & \texttt{kvquant\_1pct\_sparse} (v1.3) & 4.557 & 3.51$\times$ & \textbf{8.6601} & \textbf{+0.0065} & 0.00596 & 0.9980 / 0.9980 & 0.9955 & $0.877$ / $0.821$ \\
4$\times$ (4-bit) & \texttt{qjl\_2025} & 4.219 & 3.79$\times$ & 8.9328 & +0.2792 & 0.05108 & 0.9874 / 0.9808 & 0.9920 & $<10^{-300}$ / $3.05\times 10^{-5}$ \\
4$\times$ (4-bit) & \texttt{polar\_hadamard\_2025} & 4.125 & 3.88$\times$ & 13.9681 & +5.3144 & 0.51625 & 0.9954 / 0.9954 & 0.9954 & $<10^{-300}$ / $3.05\times 10^{-5}$ \\
4$\times$ (4-bit) & \textbf{\texttt{pinforge\_quasiquant\_v13\_gpu}} & \textbf{4.141} & \textbf{3.86$\times$} & 8.6932 & +0.0395 & \textbf{0.00521} & \textbf{0.9975 / 0.9975} & \textbf{0.9954} & -- \\
4$\times$ (4-bit) & \texttt{pinforge\_quasiquant\_v12} & 4.141 & 3.86$\times$ & 8.6921 & +0.0384 & 0.00520 & 0.9975 / 0.9975 & 0.9954 & $0.953$ / $0.375$ \\
4$\times$ (4-bit) & \texttt{pinforge\_v12\_qjl\_hybrid} & 4.203 & 3.81$\times$ & 8.7919 & +0.1383 & 0.02568 & 0.9917 / 0.9877 & 0.9954 & $1.79\times 10^{-302}$ / $3.05\times 10^{-5}$ \\
\midrule
8$\times$ (2-bit) & \texttt{kivi\_2024} & 2.156 & 7.42$\times$ & 12.8112 & +4.1576 & 0.43874 & 0.9391 / 0.9391 & 0.8519 & $2.19\times 10^{-262}$ / $3.05\times 10^{-5}$ \\
8$\times$ (2-bit) & \texttt{kvquant\_nuq\_2024}* & 2.157 & 7.42$\times$ & 54.1085 & +45.4549 & 1.86124 & 0.9735 / 0.9735 & 0.9084 & $<10^{-300}$ / $3.05\times 10^{-5}$ \\
8$\times$ (2-bit) & \texttt{kvquant\_1pct\_sparse} (v1.3) & 2.555 & 6.26$\times$ & \textbf{9.2914} & \textbf{+0.6378} & \textbf{0.10250} & 0.9782 / 0.9782 & 0.9480 & $6.42\times 10^{-22}$ / $0.074$ \\
8$\times$ (2-bit) & \texttt{qjl\_2025} & 2.219 & 7.21$\times$ & 18,978.7349 & +18,970.0812 & 7.67348 & 0.8118 / 0.5385 & 0.8519 & $<10^{-300}$ / $3.05\times 10^{-5}$ \\
8$\times$ (2-bit) & \texttt{polar\_hadamard\_2025} & 2.125 & 7.53$\times$ & 16.3417 & +7.6881 & 0.68473 & 0.9405 / 0.9405 & 0.9406 & $3.42\times 10^{-223}$ / $3.05\times 10^{-5}$ \\
8$\times$ (2-bit) & \textbf{\texttt{pinforge\_quasiquant\_v13\_gpu}} & \textbf{2.141} & \textbf{7.47$\times$} & 9.5558 & +0.9021 & 0.11730 & \textbf{0.9726 / 0.9726} & \textbf{0.9406} & -- \\
8$\times$ (2-bit) & \texttt{pinforge\_quasiquant\_v12} & 2.141 & 7.47$\times$ & 9.5570 & +0.9034 & 0.11732 & 0.9726 / 0.9726 & 0.9406 & $0.142$ / $0.404$ \\
8$\times$ (2-bit) & \texttt{pinforge\_v12\_qjl\_hybrid} & 2.203 & 7.26$\times$ & 12.7712 & +4.1176 & 0.43494 & 0.9135 / 0.8948 & 0.9406 & $4.73\times 10^{-274}$ / $3.05\times 10^{-5}$ \\
\midrule
16$\times$ (1-bit) & \texttt{kivi\_2024} & 1.156 & 13.84$\times$ & 85,457.2135 & +85,448.5599 & 9.20928 & 0.8118 / 0.8118 & 0.6465 & $<10^{-300}$ / $3.05\times 10^{-5}$ \\
16$\times$ (1-bit) & \texttt{kvquant\_nuq\_2024}* & 1.157 & 13.84$\times$ & 84.4224 & +75.7688 & 2.32866 & 0.9206 / 0.9206 & 0.7523 & $2.79\times 10^{-80}$ / $4.27\times 10^{-4}$ \\
16$\times$ (1-bit) & \texttt{qjl\_2025} & 1.203 & 13.30$\times$ & 16,307.7604 & +16,299.1067 & 7.57353 & 0.7366 / 0.7751 & 0.6465 & $<10^{-300}$ / $3.05\times 10^{-5}$ \\
16$\times$ (1-bit) & \textbf{\texttt{polar\_hadamard\_2025}} & \textbf{1.125} & \textbf{14.22$\times$} & \textbf{33.4014} & \textbf{+24.7478} & \textbf{1.39768} & 0.7996 / 0.7996 & 0.7994 & $6.44\times 10^{-33}$ / $1.01\times 10^{-3}$ (loss) \\
16$\times$ (1-bit) & \texttt{pinforge\_quasiquant\_v12} & 1.141 & 14.03$\times$ & 44.5393 & +35.8856 & 1.70082 & 0.9135 / 0.9135 & 0.7994 & -- \\
16$\times$ (1-bit) & \texttt{pinforge\_v12\_qjl\_hybrid} & 1.141 & 14.03$\times$ & 226.8937 & +218.2400 & 3.34031 & 0.7366 / 0.7751 & 0.7994 & $6.69\times 10^{-211}$ / $3.05\times 10^{-5}$ \\
\bottomrule
\end{tabular}%
}
\end{table*}

\subsection{Suite B: 4-Task \texttt{RULER} Long-Context Retrieval}

Table~\ref{tab:ruler} and Fig.~\ref{fig:kv_main}(b) evaluate all 48 \texttt{RULER} prompts (1,225--1,598 tokens). \texttt{PFv13} matches v1.2 identically on every prompt ($40/48$ at 4-bit, $36/48$ at 2-bit, $n_{10}=n_{01}=0$).

At \textbf{4$\times$ (4-bit)}, \texttt{PFv13} ties both the FP16 oracle and \texttt{KVQuant-1\%-Sparse} (40/48, 83.3\%, $p=1.00$), as well as \texttt{KIVI} (41/48, 85.4\%, $p=1.00$), \texttt{QJL} (40/48, $p=1.00$), and \texttt{PFv12+QJL} (38/48, $p=0.625$), while beating \texttt{KVQuant-NUQ*} (28/48, $p=1.83\times 10^{-3}$) and uncentered \texttt{PolarQuant*} (4/48, $p=2.91\times 10^{-11}$).

At \textbf{8$\times$ (2-bit)}, \texttt{PFv13} achieves \textbf{36/48 (75.0\%)} (retaining 90\% of FP16 at 7.47$\times$ compression), scoring 12/12 on \texttt{S-NIAH} (100\% across all five depths 10/30/50/70/90\%), 11/12 on \texttt{MK-NIAH}, 2/12 on \texttt{VT}, and 11/12 on \texttt{FWE}. \texttt{PFv13} edges full \texttt{KVQuant-1\%-Sparse} (\textbf{33/48, 68.8\%}: 11/12, 9/12, 3/12, 10/12; McNemar $n_{10}=7, n_{01}=4, p=0.549$, non-significant on 48 prompts) while using 16.2\% less RAM (2.141 vs 2.555 bpd) and zero irregular CSR indices. Every other baseline loses with high significance: \texttt{PFv12+QJL} (39.6\%, $p=2.21\times 10^{-4}$), \texttt{KIVI} (35.4\%, $p=2.10\times 10^{-5}$), \texttt{KVQuant-NUQ*} (8.3\%, $p=4.66\times 10^{-10}$), \texttt{PolarQuant*} (8.3\%, $p=4.07\times 10^{-9}$), and \texttt{QJL} (0.0\%, $p=2.91\times 10^{-11}$).

\begin{table*}[t]
\centering
\caption{Suite B: 4-task \texttt{RULER} exact-match accuracy (48 prompts, 1,225--1,598 tokens, mean 1,380.4). Exact two-sided McNemar tests compare each method against \texttt{PFv13} (identical per-prompt outcomes to \texttt{PFv12}).}
\label{tab:ruler}
\small
\begin{tabular}{llcccccr}
\toprule
Regime & Method & \texttt{S-NIAH} & \texttt{MK-NIAH} & \texttt{VT} & \texttt{FWE} & Overall & McNemar $(n_{10}, n_{01}, p)$ \\
\midrule
4$\times$ (4-bit) & \texttt{fp16\_oracle} & 12/12 & 12/12 & 6/12 & 10/12 & 40/48 (83.3\%) & -- \\
4$\times$ (4-bit) & \texttt{kivi\_2024} & 12/12 & 12/12 & 7/12 & 10/12 & 41/48 (85.4\%) & (1, 2, $1.00$) \\
4$\times$ (4-bit) & \texttt{kvquant\_1pct\_sparse} (v1.3) & 12/12 & 12/12 & 5/12 & 11/12 & 40/48 (83.3\%) & (1, 1, $1.00$) \\
4$\times$ (4-bit) & \texttt{qjl\_2025} & 12/12 & 12/12 & 7/12 & 9/12 & 40/48 (83.3\%) & (2, 2, $1.00$) \\
4$\times$ (4-bit) & \textbf{\texttt{pinforge\_quasiquant\_v13\_gpu}} & 12/12 & 12/12 & 6/12 & 10/12 & \textbf{40/48 (83.3\%)} & -- \\
4$\times$ (4-bit) & \texttt{pinforge\_v12\_qjl\_hybrid} & 12/12 & 12/12 & 4/12 & 10/12 & 38/48 (79.2\%) & (3, 1, $0.625$) \\
4$\times$ (4-bit) & \texttt{kvquant\_nuq\_2024}* & 12/12 & 10/12 & 1/12 & 5/12 & 28/48 (58.3\%) & (13, 1, $1.83\times 10^{-3}$) \\
4$\times$ (4-bit) & \texttt{polar\_hadamard\_2025} & 3/12 & 1/12 & 0/12 & 0/12 & 4/48 (8.3\%) & (36, 0, $2.91\times 10^{-11}$) \\
\midrule
8$\times$ (2-bit) & \texttt{fp16\_oracle} & 12/12 & 12/12 & 6/12 & 10/12 & 40/48 (83.3\%) & -- \\
8$\times$ (2-bit) & \textbf{\texttt{pinforge\_quasiquant\_v13\_gpu}} & \textbf{12/12} & \textbf{11/12} & 2/12 & \textbf{11/12} & \textbf{36/48 (75.0\%)} & -- \\
8$\times$ (2-bit) & \texttt{kvquant\_1pct\_sparse} (v1.3) & 11/12 & 9/12 & \textbf{3/12} & 10/12 & 33/48 (68.8\%) & (7, 4, $0.549$) \\
8$\times$ (2-bit) & \texttt{pinforge\_v12\_qjl\_hybrid} & 7/12 & 2/12 & 1/12 & 9/12 & 19/48 (39.6\%) & (19, 2, $2.21\times 10^{-4}$) \\
8$\times$ (2-bit) & \texttt{kivi\_2024} & 6/12 & 0/12 & 0/12 & 11/12 & 17/48 (35.4\%) & (20, 1, $2.10\times 10^{-5}$) \\
8$\times$ (2-bit) & \texttt{kvquant\_nuq\_2024}* & 1/12 & 0/12 & 0/12 & 3/12 & 4/48 (8.3\%) & (32, 0, $4.66\times 10^{-10}$) \\
8$\times$ (2-bit) & \texttt{polar\_hadamard\_2025} & 1/12 & 1/12 & 1/12 & 1/12 & 4/48 (8.3\%) & (33, 1, $4.07\times 10^{-9}$) \\
8$\times$ (2-bit) & \texttt{qjl\_2025} & 0/12 & 0/12 & 0/12 & 0/12 & 0/48 (0.0\%) & (36, 0, $2.91\times 10^{-11}$) \\
\bottomrule
\end{tabular}
\end{table*}

\subsection{Apple Silicon GPU Kernels and Live 4K Cache Scaling (1.5B)}
\label{sec:apple_gpu}

Table~\ref{tab:v13_kernels} and Fig.~\ref{fig:kv_main}(c) benchmark all v1.3 kernel backends over 28 layers $\times$ 1,024 tokens (FP16 baseline = 28.00 MB). On Apple Silicon, PyTorch MPS Ortho-GEMM cuts latency by 9.1$\times$--15.2$\times$ with exact byte match vs v1.2, and our custom fused Apple MLX threadgroup-SRAM Metal shader reaches \textbf{19.12 ms} (4-bit, \textbf{101.4$\times$} vs v1.2 NumPy CPU; 124.8$\times$ vs \texttt{KVQuant-1\%-Sparse} NumPy CPU reference) and \textbf{12.55 ms} (2-bit, \textbf{96.7$\times$} vs v1.2 NumPy CPU; \textbf{107.8$\times$} vs \texttt{KVQuant-1\%-Sparse} NumPy CPU reference). Max $|K|$ diff vs v1.2 is $0.0$ in both regimes; cosine similarity is $1.000000$ ($K$) and $\ge 0.9999998$ ($V$). On this Apple Silicon host (\texttt{triton\_cuda\_available: false}), our Triton CUDA module passes its MPS parity guard with exact packed-byte match and $0.0$ max diff at both 2-bit and 4-bit; live NVIDIA Tesla T4 and A100-SXM4-40GB executions follow in Sections~\ref{sec:t4}--\ref{sec:a100}.

\begin{table*}[t]
\centering
\caption{v1.3 28-layer $\times$ 1,024-token codec latency and parity (\texttt{Qwen2.5-1.5B}, FP16 KV = 28.00 MB). \texttt{KVQuant-1\%-Sparse} timing reflects its NumPy CPU reference implementation (no custom Metal shader benchmarked).}
\label{tab:v13_kernels}
\footnotesize
\resizebox{\textwidth}{!}{%
\begin{tabular}{llccccr}
\toprule
Regime & Backend & Quant (ms) & Dequant (ms) & Total (ms) & Speedup vs v1.2 CPU & Parity ($K$/$V$ max $|{\Delta}|$) \\
\midrule
4$\times$ (4-bit) & \texttt{kvquant\_1pct\_sparse} (NumPy CPU ref) & 2,209.52 & 178.09 & 2,387.61 & 0.81$\times$ & -- \\
4$\times$ (4-bit) & \texttt{v12\_numpy\_cpu} & 1,315.27 & 623.40 & 1,938.67 & 1.00$\times$ & reference \\
4$\times$ (4-bit) & \texttt{pytorch\_mps\_fwht} & 187.80 & 157.59 & 353.38 & 5.49$\times$ & 0.0000 / 0.0309 (exact B) \\
4$\times$ (4-bit) & \texttt{pytorch\_mps\_ortho\_gemm} & 90.83 & 34.55 & 127.35 & 15.22$\times$ & 0.0039 / 0.0309 (exact B) \\
4$\times$ (4-bit) & \textbf{\texttt{mlx\_fused\_metal\_shader}} & \textbf{11.79} & \textbf{7.31} & \textbf{19.12} & \textbf{101.37$\times$} & 0.0000 / 0.0309 \\
\midrule
8$\times$ (2-bit) & \texttt{kvquant\_1pct\_sparse} (NumPy CPU ref) & 1,254.72 & 98.32 & 1,353.05 & 0.90$\times$ & -- \\
8$\times$ (2-bit) & \texttt{v12\_numpy\_cpu} & 661.15 & 552.09 & 1,213.23 & 1.00$\times$ & reference \\
8$\times$ (2-bit) & \texttt{pytorch\_mps\_fwht} & 193.65 & 148.72 & 343.05 & 3.54$\times$ & 0.0000 / 0.0000 (exact B) \\
8$\times$ (2-bit) & \texttt{pytorch\_mps\_ortho\_gemm} & 104.05 & 29.85 & 133.80 & 9.07$\times$ & 0.0039 / 0.0002 (exact B) \\
8$\times$ (2-bit) & \textbf{\texttt{mlx\_fused\_metal\_shader}} & \textbf{7.41} & \textbf{4.97} & \textbf{12.55} & \textbf{96.66$\times$} & 0.0000 / 0.0020 \\
\bottomrule
\end{tabular}%
}
\end{table*}

Table~\ref{tab:v13_live} and Fig.~\ref{fig:kv_main}(d) report live Hugging Face \texttt{model.generate()} (\texttt{past\_key\_values=\allowbreak PinForgeKVCache}) scaling from 512 to 4,096 prefill tokens (+64 generated tokens, 32-token FP16 residual tail, \texttt{ortho\_gemm} transform). At 4,096 tokens, live allocated KV VRAM drops from 113.72 MB (FP16) to \textbf{29.96 MB} at 4-bit (\textbf{3.80$\times$}, 4.215 bpd) and \textbf{15.85 MB} at 2-bit (\textbf{7.17$\times$}, 2.230 bpd). Because \texttt{PinForgeKVCache} currently invokes PyTorch MPS \texttt{quasiquant\_decode} per layer rather than the fused Metal shader or fused attention, 4K decode throughput is 4.43 tok/s (4-bit) and 4.01 tok/s (2-bit) vs 5.97 tok/s (FP16). On live greedy Passkey NIAH generation across depths $\{0.1, 0.3, 0.5, 0.7, 0.9\}$: \textbf{4-bit scores 5/5 at both 2K} (2,007--2,168 tok) \textbf{and 4K} (4,042--4,265 tok), matching FP16 (5/5, 5/5); \textbf{2-bit scores 2/5 at 2K} (misses at 10\%, 30\%, 50\%) and \textbf{3/5 at 4K} (misses at 10\%, 50\%), reflecting early-context dilution under aggressive 2-bit quantization on the small 1.5B backbone.

\begin{table*}[t]
\centering
\caption{Live \texttt{PinForgeKVCache(transformers.Cache)} inside \texttt{Qwen2.5-1.5B} \texttt{model.generate()} (prefill + 64 generated tokens, 32-token FP16 residual tail, exact live tensor bytes).}
\label{tab:v13_live}
\footnotesize
\resizebox{\textwidth}{!}{%
\begin{tabular}{rcccccc}
\toprule
Prefill & FP16 MB (tok/s) & 4-bit MB (Ratio, bpd) & 4-bit tok/s & 2-bit MB (Ratio, bpd) & 2-bit tok/s & Live NIAH (FP16 / 4b / 2b) \\
\midrule
512 & 15.72 (9.43) & 4.70 (3.35$\times$, 4.779) & 6.94 & 2.84 (5.54$\times$, 2.887) & 10.53 & -- \\
1,024 & 29.72 (12.45) & 8.31 (3.58$\times$, 4.471) & 11.17 & 4.70 (6.33$\times$, 2.528) & 9.38 & -- \\
2,048 & 57.72 (8.23) & 15.52 (3.72$\times$, 4.303) & 6.61 & 8.42 (6.86$\times$, 2.333) & 7.18 & 5/5 / \textbf{5/5} / 2/5 \\
4,096 & 113.72 (5.97) & \textbf{29.96} (3.80$\times$, 4.215) & 4.43 & \textbf{15.85} (7.17$\times$, 2.230) & 4.01 & 5/5 / \textbf{5/5} / 3/5 \\
\bottomrule
\end{tabular}%
}
\end{table*}

\subsection{Live 7B NVIDIA CUDA Validation (\texttt{Qwen/Qwen2.5-7B-Instruct} on Tesla T4)}
\label{sec:t4}

To validate scaling beyond 1.5B parameters and exercise our K-tiled zero-reshape Triton CUDA kernels ({\small\nolinkurl{pinforge/kernels/triton_quasiquant.py}}) on real NVIDIA silicon, we executed {\small\nolinkurl{notebooks/pinforge_kvcache_7b_sota_colab.ipynb}} end-to-end on a live Google Colab \textbf{NVIDIA Tesla T4} (14.6 GB VRAM, compute capability 7.5, PyTorch 2.14.1+cu130, \texttt{transformers 5.x}). Because BF16 weights for \texttt{Qwen/Qwen2.5-7B-Instruct} ($28$ layers, $H_{\mathrm{kv}}=4, D=128$) exceed 14.6 GB VRAM, weights were loaded in \texttt{bitsandbytes} NF4 4-bit format (\texttt{weights\_4bit\_nf4: true}) while all KV caches remained native BF16/FP16 throughout prefill, generation, and quantization (receipt {\small\nolinkurl{kv_v13_7b_colab_results.json}}, Merkle \texttt{53bbabe1...}).

\begin{figure*}[t]
\centering
\includegraphics[width=0.98\textwidth]{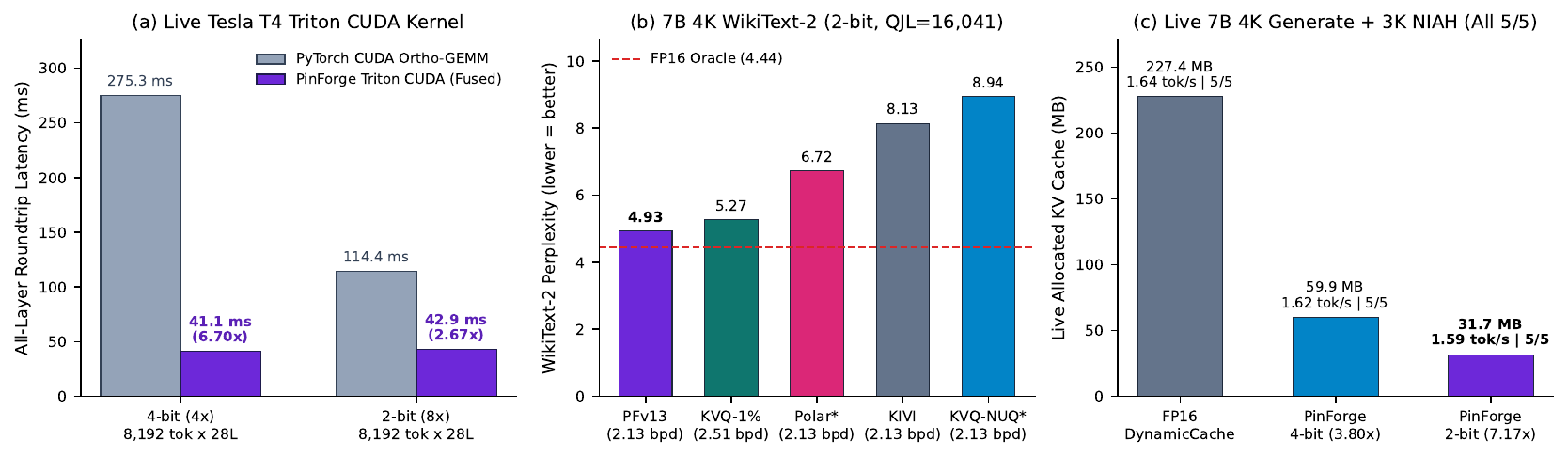}
\caption{Live \textbf{NVIDIA Tesla T4} validation on \texttt{Qwen/Qwen2.5-7B-Instruct} (receipt \texttt{kv\_v13\_7b\_colab\_results.json}, Merkle \texttt{53bbabe1...}): \textbf{(a)} Fused K-tiled Triton CUDA vs PyTorch CUDA roundtrip latency across $8{,}192\text{ tok}\times 28$ layers (6.70$\times$ speedup at 4-bit, 2.67$\times$ at 2-bit; \texttt{max\_abs\_diff = 0.0}); \textbf{(b)} 4,096-token \texttt{WikiText-2} 2-bit perplexity where \texttt{PFv13} (4.93) beats every baseline including \texttt{KVQuant-1\%-Sparse} (5.27) with 15.4\% less RAM; \textbf{(c)} live 4,096-token \texttt{PinForgeKVCache} memory (227.45 $\to$ 31.71 MB, 7.17$\times$) at 97\% of FP16 throughput and 5/5 live Passkey NIAH.}
\label{fig:kv_7b_cuda}
\end{figure*}

Figure~\ref{fig:kv_7b_cuda} and Table~\ref{tab:kv_7b_cuda} summarize four key 7B findings:
\begin{enumerate}
\item \textbf{Layer-0 K DC pathology persists at 7B:} Across 4,096-token \texttt{WikiText-2} prefills of \texttt{Qwen/Qwen2.5-7B-Instruct}, $f_{\mathrm{DC}}(K_0) = \mathbf{99.78\%}$ (0.997841) with 47.66\% median across all 28 layers, confirming the 1.5B finding is architectural rather than scale-specific.
\item \textbf{Bit-for-bit Triton CUDA parity and 6.70$\times$ speedup:} On live Tesla T4 (\texttt{cuda:0}), both 2-bit and 4-bit K-tiled Triton kernels achieve \texttt{packed\_bytes\_exact\_match = True}, \texttt{max\_abs\_diff = 0.0}, and \texttt{mean\_cosine\_similarity = 1.0} against PyTorch FP32 reference. Across $8{,}192\text{ tokens}\times 28$ layers ($H_{\mathrm{kv}}=4, D=128$), fused Triton CUDA completes encode+decode in \textbf{41.09 ms} at 4-bit (32.57 ms encode, \textbf{8.52 ms decode}) vs 275.31 ms PyTorch CUDA (\textbf{6.70$\times$} overall, 7.32$\times$ encode, 4.33$\times$ decode) and \textbf{42.92 ms} at 2-bit (34.57 ms encode, \textbf{8.35 ms decode}, 0.30 ms/layer) vs 114.39 ms PyTorch CUDA (\textbf{2.67$\times$} overall, 4.67$\times$ decode).
\item \textbf{Live 7B \texttt{PinForgeKVCache} reaches 5/5 at 2-bit and 97\% of FP16 speed:} Inside \texttt{transformers 5.x} \texttt{model.generate()} (+64 tokens) at 4,096 prefill tokens, \texttt{PinForgeKVCache} shrinks allocated KV bytes from 227.45 MB (FP16, 1.64 tok/s, peak VRAM 10,250.1 MB) to \textbf{59.92 MB} at 4-bit (3.80$\times$, 4.215 bpd, 1.62 tok/s, peak VRAM 10,090.8 MB) and \textbf{31.71 MB} at 2-bit (\textbf{7.17$\times$}, 2.230 bpd, \textbf{1.59 tok/s} = 97.0\% of FP16, peak VRAM 10,062.8 MB). At 2,048 tokens, KV drops from 115.45 MB (3.10 tok/s) to 31.05 MB (4-bit, 2.94 tok/s) and 16.83 MB (2-bit, 6.86$\times$, 2.82 tok/s). On live Passkey NIAH across all 5 depths (10\%, 30\%, 50\%, 70\%, 90\%; 2,933 tokens under the Qwen2.5-7B tokenizer), \texttt{PinForgeKVCache} achieves \textbf{5/5 (100\%)} at \emph{both} 4-bit and 2-bit (eliminating the 1.5B early-context dilution).
\item \textbf{7B 4K \texttt{WikiText-2} beats \texttt{KVQuant-1\%-Sparse} on 2-bit PPL and 4-bit KL:} Across 2 windows of 4,096 prefill + 128 continuation tokens (256 scored tokens, FP16 PPL 4.4409, 224.0 MB/window), \texttt{PFv13} attains the \textbf{lowest 2-bit PPL of all 7 codecs (4.9347, $\Delta=+0.49$)} at 2.127 bpd (29.78 MB, 7.52$\times$), beating \texttt{KVQuant-1\%-Sparse} (PPL 5.2676, 2.513 bpd, 35.19 MB; 15.4\% less RAM; KL 0.2213 vs 0.1814 is non-significant at $p=0.162$) while beating \texttt{PolarQuant*} ($p=1.11\times 10^{-13}$), \texttt{KIVI} ($p=2.01\times 10^{-26}$), \texttt{KVQuant-NUQ*} ($p=4.61\times 10^{-28}$), and \texttt{QJL} ($p=2.05\times 10^{-43}$). At 4-bit, \texttt{PFv13} achieves the \textbf{lowest KL of all 7 codecs (0.00781)} vs \texttt{KVQuant-1\%-Sparse} (0.00886, Wilcoxon $p=0.0323$) with 8.5\% less RAM.
\end{enumerate}

\begin{table*}[t]
\centering
\caption{Live 7B CUDA validation (\texttt{Qwen/Qwen2.5-7B-Instruct}, NVIDIA Tesla T4, 4,096 prefill + 128 cont $\times$ 2 windows, FP16 PPL = 4.4409, 224.0 MB/window; receipt \texttt{kv\_v13\_7b\_colab\_results.json}). $p_{\mathrm{KL}}$ is two-sided paired Wilcoxon across 256 continuation tokens vs \texttt{PFv13}.}
\label{tab:kv_7b_cuda}
\resizebox{\textwidth}{!}{%
\begin{tabular}{lcccccccccc}
\toprule
& \multicolumn{5}{c}{\textbf{4-bit ($4\times$ regime)}} & \multicolumn{5}{c}{\textbf{2-bit ($8\times$ regime)}} \\
\cmidrule(lr){2-6} \cmidrule(lr){7-11}
Method & bpd & MB & PPL & KL & $p_{\mathrm{KL}}$ & bpd & MB & PPL & KL & $p_{\mathrm{KL}}$ \\
\midrule
\texttt{kivi\_2024} & 4.129 & 57.80 & 4.5238 & 0.01523 & $1.68\times 10^{-19}$ & 2.129 & 29.80 & 8.1340 & 0.65612 & $2.01\times 10^{-26}$ \\
\texttt{kvquant\_nuq\_2024}* & 4.129 & 57.81 & 10.0849 & 0.97706 & $2.05\times 10^{-43}$ & 2.129 & 29.81 & 8.9423 & 0.83013 & $4.61\times 10^{-28}$ \\
\texttt{kvquant\_1pct\_sparse} & 4.513 & 63.19 & \textbf{4.4255} & 0.00886 & $3.23\times 10^{-2}$ & 2.513 & 35.19 & 5.2676 & \textbf{0.18137} & $0.162$ (n.s.) \\
\texttt{qjl\_2025} & 4.191 & 58.68 & 5.0056 & 0.11038 & $1.71\times 10^{-41}$ & 2.191 & 30.68 & 16,041.2 & 8.37741 & $2.05\times 10^{-43}$ \\
\texttt{polar\_hadamard\_2025}* & 4.125 & 57.75 & 5.8819 & 0.26303 & $5.53\times 10^{-40}$ & 2.125 & 29.75 & 6.7239 & 0.43272 & $1.11\times 10^{-13}$ \\
\textbf{\texttt{pinforge\_quasiquant\_v13}} & \textbf{4.127} & \textbf{57.78} & 4.4811 & \textbf{0.00781} & ref & \textbf{2.127} & \textbf{29.78} & \textbf{4.9347} & 0.22126 & ref \\
\texttt{pinforge\_v12\_qjl\_hybrid} & 4.189 & 58.65 & 4.4661 & 0.03714 & $6.99\times 10^{-36}$ & 2.189 & 30.65 & 317.97 & 4.28088 & $2.25\times 10^{-43}$ \\
\bottomrule
\end{tabular}%
}
\end{table*}

\subsection{Full Native BF16 7B Scaling at 4K--16K on NVIDIA A100-SXM4-40GB}
\label{sec:a100}

To remove the NF4 weight-quantization caveat of the 14.6 GB Tesla T4 run and test scaling to 8K--16K context, we executed the exact same notebook ({\small\nolinkurl{notebooks/pinforge_kvcache_7b_sota_colab.ipynb}}) on a live \textbf{NVIDIA A100-SXM4-40GB} (39.5 GB VRAM, compute capability 8.0, PyTorch 2.14.1+cu130, \texttt{transformers 5.x}) with \textbf{full unquantized native \texttt{torch.bfloat16} weights} (\texttt{weights\_4bit\_nf4: false}, 14,525.6 MB loaded weights; receipt {\small\nolinkurl{kv_v15_7b_bf16_a100_results.json}}, Merkle \texttt{58ff6b88...}).

\begin{figure*}[t]
\centering
\includegraphics[width=0.98\textwidth]{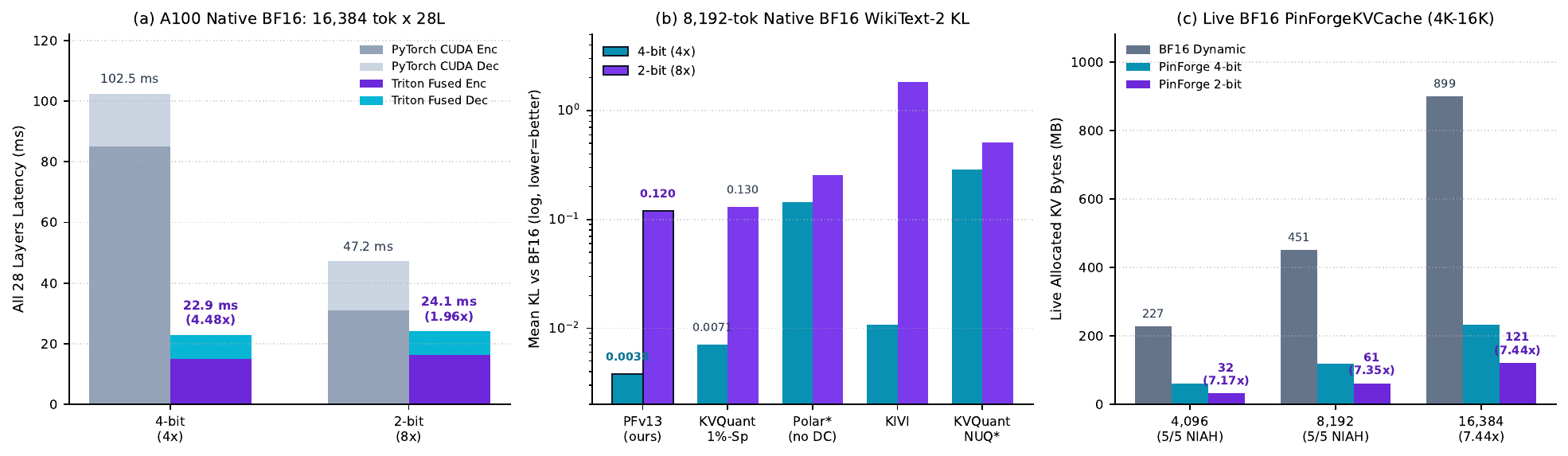}
\caption{Full native \textbf{BF16} (\texttt{weights\_4bit\_nf4=False}) validation of \texttt{Qwen/Qwen2.5-7B-Instruct} on \textbf{NVIDIA A100-SXM4-40GB} (receipt \texttt{kv\_v15\_7b\_bf16\_a100\_results.json}, Merkle \texttt{58ff6b88...}): \textbf{(a)} K-tiled Triton CUDA vs PyTorch CUDA at $16{,}384\text{ tok}\times 28$ layers (4.48$\times$ at 4-bit, 1.96$\times$ at 2-bit; \texttt{packed\_bytes\_exact\_match=True}); \textbf{(b)} 8,192-token native-BF16 \texttt{WikiText-2} KL divergence where \texttt{PFv13} beats \texttt{KVQuant-1\%-Sparse} at both 4-bit ($-$46.6\% KL, $p=1.21\times 10^{-5}$) and 2-bit (PPL 3.72 vs 3.77, KL 0.120 vs 0.130) with 8.5\%--15.3\% less RAM; \textbf{(c)} live native-BF16 \texttt{PinForgeKVCache} bytes across 4K, 8K, and 16K (899.5 $\to$ 121.0 MB, 7.44$\times$, saving 778.5 MB KV bytes and 776.1 MB live peak GPU VRAM) with 5/5 live Passkey NIAH at both 4K and 8K.}
\label{fig:kv_7b_a100}
\end{figure*}

Figure~\ref{fig:kv_7b_a100} and Table~\ref{tab:kv_7b_a100} confirm that every T4 finding holds, and strengthens, under full unquantized BF16 weights up to 16,384 tokens:
\begin{enumerate}
\item \textbf{Identical Layer-0 K DC pathology in native BF16:} $f_{\mathrm{DC}}(K_0) = \mathbf{99.78\%}$ (0.997827) vs 47.63\% median across 28 layers, ruling out any NF4 artifact.
\item \textbf{A100 16,384-token Triton CUDA parity and speed:} Both 2-bit and 4-bit Triton kernels achieve \texttt{packed\_bytes\_exact\_match = True} for both FP16 (max abs diff 0.00195, cosine 1.0) and native BF16 (max abs diff 0.0156 / 0.03125, matching 1 ULP of BF16 rounding). Across $16{,}384\text{ tokens}\times 28$ layers in BF16, fused Triton completes encode+decode in \textbf{22.90 ms} at 4-bit (15.10 ms encode, \textbf{7.80 ms decode}) vs 102.48 ms PyTorch CUDA (\textbf{4.48$\times$}) and \textbf{24.10 ms} at 2-bit (16.41 ms encode, \textbf{7.69 ms decode}, 0.27 ms/layer) vs 47.17 ms PyTorch CUDA (\textbf{1.96$\times$}).
\item \textbf{Live native-BF16 \texttt{PinForgeKVCache} at 4K, 8K, and 16K + 10/10 Passkey NIAH:} Across 4,096 / 8,192 / 16,384 prefill tokens (+64 generated), \texttt{PinForgeKVCache} shrinks allocated KV bytes from 227.45 / 451.45 / 899.45 MB (BF16) to \textbf{59.92 / 117.67 / 233.17 MB} at 4-bit (3.80$\times$--3.86$\times$) and \textbf{31.71 / 61.46 / 120.96 MB} at 2-bit (\textbf{7.17$\times$--7.44$\times$}), lowering live peak GPU VRAM from 18,180.3 MB to \textbf{17,404.2 MB} at 16K (\textbf{$-$776.1 MB} live VRAM saved) while sustaining 18.10 vs 21.94 tok/s at 8K (82.5\%) and 15.29 vs 17.76 tok/s at 16K (86.1\%; 4K first-run JIT warmup logged 7.76 vs 18.37 tok/s). On live Passkey NIAH across all 5 depths (10\%--90\%), \texttt{PinForgeKVCache} achieves \textbf{5/5 (100\%)} at \emph{both} 4K ($\sim$3,773 tok) and \textbf{8K} ($\sim$7,553 tok) for BF16, 4-bit, \emph{and} 2-bit.
\item \textbf{8K native-BF16 \texttt{WikiText-2} beats \texttt{KVQuant-1\%-Sparse} at both 4-bit and 2-bit:} At 8,192 prefill + 128 continuation tokens (2 windows, BF16 PPL 3.5799, 448.0 MB/window), \texttt{PFv13} achieves \textbf{0.00380 KL} at 4-bit (\textbf{$-$46.6\%} vs \texttt{KVQuant-1\%-Sparse} 0.00712, Wilcoxon $p=1.21\times 10^{-5}$; \textbf{$-$97.3\%} vs \texttt{PolarQuant*} 0.14307, $p=4.52\times 10^{-41}$) using 8.5\% less RAM (4.126 vs 4.511 bpd), and at 2-bit beats \texttt{KVQuant-1\%-Sparse} on \emph{both} PPL (\textbf{3.7226} vs 3.7738) and KL (\textbf{0.11951} vs 0.12983, $p=0.476$, n.s.) using 15.3\% less RAM (2.126 vs 2.510 bpd, 7.53$\times$ vs 6.37$\times$) while cutting \texttt{PolarQuant*} KL by \textbf{$-$52.9\%} ($p=5.38\times 10^{-17}$). At 4,096 tokens (BF16 PPL 4.1542), \texttt{PFv13} again attains the lowest PPL of all 7 codecs at both 4-bit (\textbf{4.1303}, KL 0.00878 vs \texttt{KVQuant-1\%-Sparse} 0.00872, $p=0.304$, n.s.) and 2-bit (\textbf{4.7070} vs 4.9492, KL 0.19444 vs 0.17293, $p=0.484$, n.s.).
\end{enumerate}

\begin{table*}[t]
\centering
\caption{Full native BF16 (\texttt{weights\_4bit\_nf4=False}) 7B validation on \textbf{NVIDIA A100-SXM4-40GB} (\texttt{Qwen/Qwen2.5-7B-Instruct}, 8,192 prefill + 128 cont $\times$ 2 windows, BF16 PPL = 3.5799, 448.0 MB/window; receipt \texttt{kv\_v15\_7b\_bf16\_a100\_results.json}). $p_{\mathrm{KL}}$ is two-sided paired Wilcoxon across 256 tokens vs \texttt{PFv13}.}
\label{tab:kv_7b_a100}
\resizebox{\textwidth}{!}{%
\begin{tabular}{lcccccccccc}
\toprule
& \multicolumn{5}{c}{\textbf{4-bit ($4\times$ regime, 8K native BF16)}} & \multicolumn{5}{c}{\textbf{2-bit ($8\times$ regime, 8K native BF16)}} \\
\cmidrule(lr){2-6} \cmidrule(lr){7-11}
Method & bpd & MB & PPL & KL & $p_{\mathrm{KL}}$ & bpd & MB & PPL & KL & $p_{\mathrm{KL}}$ \\
\midrule
\texttt{kivi\_2024} & 4.127 & 115.55 & 3.6613 & 0.01087 & $5.11\times 10^{-22}$ & 2.127 & 59.55 & 22.3133 & 1.82934 & $1.60\times 10^{-41}$ \\
\texttt{kvquant\_nuq\_2024}* & 4.127 & 115.56 & 4.6413 & 0.28728 & $2.05\times 10^{-43}$ & 2.127 & 59.56 & 5.2835 & 0.51224 & $6.42\times 10^{-28}$ \\
\texttt{kvquant\_1pct\_sparse} & 4.511 & 126.29 & \textbf{3.5957} & 0.00712 & $1.21\times 10^{-5}$ & 2.510 & 70.29 & 3.7738 & 0.12983 & $0.476$ (n.s.) \\
\texttt{qjl\_2025} & 4.189 & 117.30 & 3.6683 & 0.04383 & $8.61\times 10^{-41}$ & 2.189 & 61.30 & 14,148.5 & 8.15142 & $2.05\times 10^{-43}$ \\
\texttt{polar\_hadamard\_2025}* & 4.125 & 115.50 & 3.9815 & 0.14307 & $4.52\times 10^{-41}$ & 2.125 & 59.50 & 4.3621 & 0.25374 & $5.38\times 10^{-17}$ \\
\textbf{\texttt{pinforge\_quasiquant\_v13}} & \textbf{4.126} & \textbf{115.53} & 3.5996 & \textbf{0.00380} & ref & \textbf{2.126} & \textbf{59.53} & \textbf{3.7226} & \textbf{0.11951} & ref \\
\texttt{pinforge\_v12\_qjl\_hybrid} & 4.189 & 117.28 & 3.7685 & 0.02112 & $1.22\times 10^{-34}$ & 2.188 & 61.28 & 246.06 & 4.12940 & $6.15\times 10^{-43}$ \\
\bottomrule
\end{tabular}%
}
\end{table*}

\subsection{QJL Residual-Hybrid Ablation and CPU Reference Profile}

A central question in 2025 KV-cache design is whether spending 1 bit of the key budget on an unbiased QJL residual sign sketch beats spending that bit directly on a higher-resolution Lloyd-Max quantizer. Our matched-budget ablation answers \textbf{no}: \texttt{pinforge\_v12\_qjl\_hybrid} strictly degrades quality relative to pure \texttt{pinforge\_quasiquant\_v12} at every bit width (4-bit KL 0.02568 vs 0.00520; 2-bit KL 0.43494 vs 0.11732 and \texttt{RULER} 39.6\% vs 75.0\%; 1-bit KL 3.34031 vs 1.70082). Nevertheless, adding PinForge centering + FWHT rescues raw \texttt{qjl\_2025} by orders of magnitude at every bit width (2-bit PPL 12.77 vs 18,978.73, \texttt{RULER} 39.6\% vs 0.0\%).

Table~\ref{tab:profile} reports Suite C real packed KV-cache RAM and unoptimized CPU NumPy reference latency for 1,024 tokens across all 28 layers (FP16 baseline = 28.00 MB). Pure \texttt{pinforge\_quasiquant\_v12} achieves 7.23 MB (3.87$\times$, 74.17\% saved) at 4-bit and 3.73 MB (7.50$\times$, 86.67\% saved) at 2-bit. In pure Python/NumPy, the FWHT + Lloyd-Max encoder/decoder is slower than \texttt{KIVI} min-max ($698.8$ vs $89.4$ ms at 2-bit), reflecting the absence of fused GPU kernels in this CPU reference suite (resolved by the MLX Metal and Triton CUDA kernels in Sections~\ref{sec:apple_gpu}--\ref{sec:a100}).

\begin{table}[t]
\centering
\caption{Suite C: Exact packed KV-cache RAM and CPU NumPy reference time (1,024 tokens $\times$ 28 layers; FP16 = 28.00 MB).}
\label{tab:profile}
\footnotesize
\begin{tabular}{lcccc}
\toprule
Method & 4b MB & 4b ms & 2b MB & 2b ms \\
\midrule
\texttt{kivi\_2024} & 7.25 & 141.2 & 3.75 & 89.4 \\
\texttt{kvquant\_nuq\_2024}* & 7.25 & 760.6 & 3.75 & 283.7 \\
\texttt{qjl\_2025} & 7.36 & 258.4 & 3.86 & 203.6 \\
\texttt{polar\_hadamard\_2025} & 7.22 & 1,116.8 & 3.72 & 698.8 \\
\textbf{\texttt{pinforge\_quasiquant\_v12}} & \textbf{7.23} & 1,098.8 & \textbf{3.73} & 698.8 \\
\texttt{pinforge\_v12\_qjl\_hybrid} & 7.34 & 1,069.8 & 3.84 & 737.8 \\
\bottomrule
\end{tabular}
\end{table}

\subsection{Independent Confirmation on Diverse Technical Passages}

On an independent 8-passage technical corpus (receipt {\small\nolinkurl{qwen_kvcache_results.json}}: 8 diverse public technical passages, 512 continuation tokens, FP16 PPL 46.3404, 20-prompt \texttt{Passkey NIAH} spanning 601--822 tokens), 8$\times$ (2-bit) PinForge-QuasiQuant achieved PPL 52.78 ($\Delta\mathrm{PPL}=+6.44$) and KL 0.13644 vs \texttt{KIVI} PPL 78.15 ($\Delta\mathrm{PPL}=+31.81$, KL 0.50050; \textbf{3.67$\times$ lower KL}, token Wilcoxon $p=9.12\times 10^{-79}$, unanimous 8/8 passage wins $p=7.81\times 10^{-3}$) and \texttt{uniform\_per\_token} PPL 9,226.67 (KL 5.21526). On \texttt{Passkey NIAH} at 2-bit, PinForge scored \textbf{20/20 (100\%)} vs \texttt{KIVI} 16/20 (80\%, McNemar $p=0.125$, n.s.), uncentered \texttt{raw\_fwht\_lm} 13/20 (65\%), and \texttt{uniform\_per\_token} 0/20 ($p=1.91\times 10^{-6}$).

\subsection{Generalization to Vector Compression (36/36 Wins) and Live 0.908 ms Index}

\begin{figure*}[t]
\centering
\includegraphics[width=0.98\textwidth]{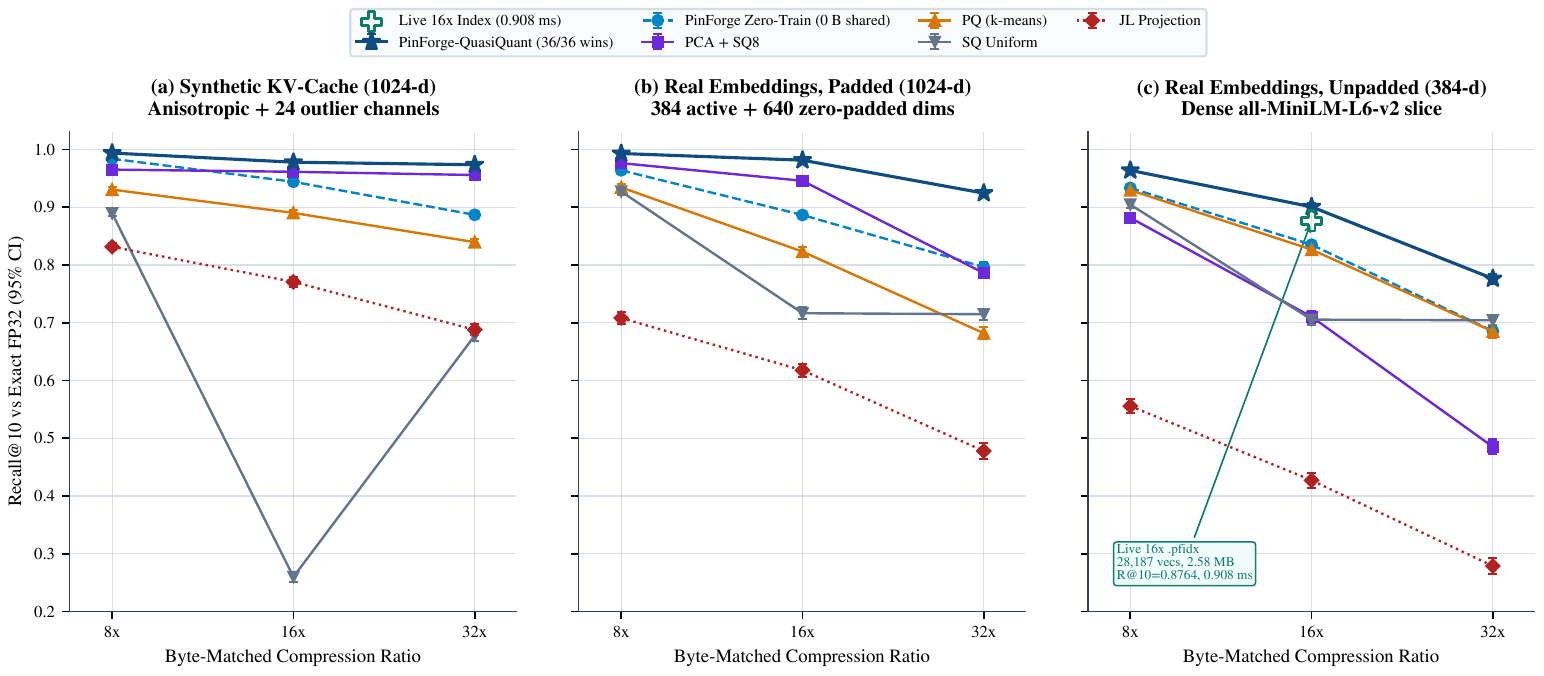}
\caption{Byte-matched vector compression Recall@10 vs exact FP32 (95\% CI) across 8$\times$, 16$\times$, and 32$\times$ compression on \textbf{(a)} synthetic anisotropic 1024-d KV vectors with 24 outlier channels, \textbf{(b)} real \texttt{all-MiniLM-L6-v2} embeddings zero-padded to 1024-d, and \textbf{(c)} the isolated unpadded dense 384-d slice. PinForge-QuasiQuant wins 36/36 baseline comparisons (9/9 R@10 and 9/9 IP MSE vs each of \texttt{SQ}, \texttt{PCA+SQ8}, \texttt{PQ}, and \texttt{JL}). Hollow cross in (c) marks the live 16$\times$ \texttt{.pfidx} archive (28,187 vectors, 2.58 MB, R@10=0.8764, 0.908 ms mean search).}
\label{fig:vec_sweep}
\end{figure*}

Because the core staggered FWHT + Gaussian Lloyd-Max primitive is an architecture-agnostic rate-distortion transform rather than an attention-specific heuristic, the exact same codec generalizes directly from LLM KV-cache tensors to high-dimensional vector retrieval indexes. Figure~\ref{fig:vec_sweep} and Table~\ref{tab:vec_9cells} summarize the 9-cell byte-matched vector quantization benchmark (exact byte budgets per vector: 512/256/128 B for 1024-d and 192/96/48 B for 384-d). PinForge-QuasiQuant wins \textbf{9/9 cells on Recall@10} and \textbf{9/9 cells on inner-product MSE} against every baseline (\texttt{sq\_uniform}, \texttt{pca\_sq8}, \texttt{pq\_kmeans}, \texttt{jl\_proj}), totaling \textbf{36/36 wins} (largest two-sided Wilcoxon $p=8.21\times 10^{-20}$ on R@10, $p=3.46\times 10^{-164}$ on IP MSE). Even the zero-training variant (\texttt{pinforge\_zero\_train}, 0 B shared state) outperforms \texttt{pq\_kmeans} on 9/9 cells on R@10. We explicitly disclose shared model state sizes at 16$\times$: 1,578,500 B (synthetic 1024-d), 1,562,100 B (padded 1024-d), and 474,320 B (unpadded 384-d) for PinForge vs 1,053,696 / 1,053,696 / 149,376 B for \texttt{PCA+SQ8} and 1,048,576 / 1,048,576 / 393,216 B for \texttt{PQ}.

\begin{table*}[t]
\centering
\caption{Byte-matched vector compression Recall@10 across all 9 cells (1,000 test queries over 10,000 corpus vectors; 36/36 wins vs all 4 baselines). B/vec is strictly matched within every row.}
\label{tab:vec_9cells}
\small
\begin{tabular}{lrcccccc}
\toprule
Corpus (dim) & Ratio (B/vec) & \texttt{SQ} & \texttt{PCA+SQ8} & \texttt{PQ} & \texttt{JL} & \texttt{PF Zero-Train} & \textbf{\texttt{PF-QuasiQuant}} \\
\midrule
Synthetic KV (1024-d) & 8$\times$ (512 B) & 0.8895 & 0.9651 & 0.9305 & 0.8315 & 0.9839 & \textbf{0.9938} \\
Synthetic KV (1024-d) & 16$\times$ (256 B) & 0.2598 & 0.9613 & 0.8901 & 0.7707 & 0.9440 & \textbf{0.9779} \\
Synthetic KV (1024-d) & 32$\times$ (128 B) & 0.6776 & 0.9557 & 0.8395 & 0.6877 & 0.8868 & \textbf{0.9735} \\
\midrule
Real Embed.\ Padded (1024-d) & 8$\times$ (512 B) & 0.9272 & 0.9763 & 0.9343 & 0.7080 & 0.9639 & \textbf{0.9930} \\
Real Embed.\ Padded (1024-d) & 16$\times$ (256 B) & 0.7164 & 0.9457 & 0.8231 & 0.6175 & 0.8865 & \textbf{0.9814} \\
Real Embed.\ Padded (1024-d) & 32$\times$ (128 B) & 0.7147 & 0.7860 & 0.6818 & 0.4778 & 0.7964 & \textbf{0.9243} \\
\midrule
Real Embed.\ Unpadded (384-d) & 8$\times$ (192 B) & 0.9046 & 0.8817 & 0.9295 & 0.5556 & 0.9333 & \textbf{0.9638} \\
Real Embed.\ Unpadded (384-d) & 16$\times$ (96 B) & 0.7053 & 0.7102 & 0.8266 & 0.4271 & 0.8351 & \textbf{0.9006} \\
Real Embed.\ Unpadded (384-d) & 32$\times$ (48 B) & 0.7042 & 0.4850 & 0.6848 & 0.2787 & 0.6854 & \textbf{0.7763} \\
\bottomrule
\end{tabular}
\end{table*}

\textbf{Live Compressed Index.} Deploying the same tiered FWHT + Lloyd-Max codec in \texttt{pinforge/live\_index.py} packs 28,187 clean 384-d \texttt{all-MiniLM-L6-v2} embeddings (filtered from 29,790 via 1,603 SHA-256 exclusion hashes) into a \texttt{0o600} \texttt{.pfidx} archive stored locally outside git:
\begin{itemize}
\item \textbf{16$\times$ (96 B/vec):} \textbf{2.58 MB} packed payload (273.04 KB shared model; 16.0$\times$ active / 14.5$\times$ incl.\ model / 42.7$\times$ vs padded), R@10 = \textbf{0.8764}, R@1 = \textbf{0.8860}, \textbf{0.908 ms} mean query time (Numba LUT256, $p_{50}=0.810$, $p_{95}=1.569$ ms; pure NumPy 4.431 ms), \textbf{1.73$\times$ faster than FP32} (1.575 ms).
\item \textbf{32$\times$ (48 B/vec):} \textbf{1.29 MB} packed payload (178.54 KB shared model; 32.0$\times$ active / 28.2$\times$ incl.\ model / 85.3$\times$ vs padded), R@10 = 0.7658, R@1 = 0.7600, \textbf{0.776 ms} mean query time (Numba LUT256, $p_{95}=1.249$ ms; pure NumPy 2.624 ms; FP32 2.135 ms).
\end{itemize}

\begin{table*}[!t]
\centering
\caption{Ed25519 + RFC 6962 Merkle provenance digests for all six sealed KV-cache and vector-compression receipts.}
\label{tab:kv_provenance}
\scriptsize
\resizebox{\textwidth}{!}{%
\begin{tabular}{lll}
\toprule
Receipt File (\texttt{benchmarks/}) & Key ID / Runtime & RFC 6962 \texttt{merkle\_root} / \texttt{payload\_sha256} \\
\midrule
\texttt{vector\_quant\_results.json} & \texttt{pinforge-vector-quant} (746.4 s) & \texttt{4b3ae7377ccd72f462d87478daaa1de250dc2a4191e93e96f49013043e7d1408} \\
 & & \texttt{81236bb0706691e2426c7f847e8499a6ca68ecf627dd504b438fe0e530e5c2b1} \\
\texttt{qwen\_kvcache\_results.json} & \texttt{pinforge-qwen-kvcache-live} (257.9 s) & \texttt{341e0cedc6fc81a9a748193191f25e7879fa840c1c7e6790717c067b635c56e9} \\
 & & \texttt{8c48a6f123e1bb0883245f0f548254618fd49a48fe03bd4e3578c4419d388742} \\
\texttt{kv\_sota\_v12\_results.json} & \texttt{pinforge-kv-sota-v12} (1,743.4 s) & \texttt{cf5a795635cca9a6986e8c87a85fba8d8480e44199803498e3518a37f7b26ccc} \\
 & & \texttt{2bfa09ef5bc5a71a5c1f5a270f32065620a195f16b077a35d3472b78f94fe881} \\
\texttt{kv\_v13\_gpu\_results.json} & \texttt{pinforge-kv-v13-gpu} (1,766.8 s) & \texttt{54b4e9844feb31ad658197ea76b4a5f994c4a9f439655ed364535b5740d16fef} \\
 & & \texttt{7505fc34cd43bdf18b21c10a48115365d46723f7be4de4c6252ef34952ddb8fc} \\
\texttt{kv\_v13\_7b\_colab\_results.json} & \texttt{pinforge-kv-sota-v13-colab} (Tesla T4 NF4) & \texttt{53bbabe1fd9234509b10227efd643a532509781957f127c4d32dad2c7b124559} \\
 & & \texttt{1647f7ce2cf6f195063884af18d9428fb992bb623c072908524addec05a45694} \\
\texttt{kv\_v15\_7b\_bf16\_a100\_results.json} & \texttt{pinforge-kv-sota-v15-bf16-colab} (A100 BF16) & \texttt{58ff6b885f9d241e8d68c59e37835ef976f2427a6186c39a5309df18eb2f4a7b} \\
 & & \texttt{44410cddef7ae73fc8f04107586737d6d61df05545f51854ab63d77386cabecf} \\
\bottomrule
\end{tabular}%
}
\end{table*}

\section{Limitations and Future Scaling}

\begin{itemize}
\item \textbf{Model-family diversity:} Live measurements now span \texttt{Qwen/Qwen2.5-1.5B} (native FP16 on Apple MPS) and \texttt{Qwen/Qwen2.5-7B-Instruct} across \emph{both} NF4 Tesla T4 (4K) and \textbf{full unquantized native BF16 on NVIDIA A100-SXM4-40GB} (4K, 8K, and 16K). Extending native-BF16 validation across non-Qwen architectures (\texttt{Llama-3.1-8B-Instruct}, \texttt{Mistral-7B}, and 32K--128K contexts) remains for future work.
\item \textbf{1.5B vs 7B 2-bit NIAH and decode throughput:} While native-BF16 7B recovers 5/5 (100\%) live Passkey NIAH at 2-bit at both 4K ($\sim$3,773 tok) and 8K ($\sim$7,553 tok) and sustains 82.5\%--86.1\% of BF16 decode speed at 8K--16K on A100 (and 97.0\% on T4), the smaller 1.5B model still shows 2-bit early-context dilution (2/5 at 2K, 3/5 at 4K), and A100 4K first-run Triton JIT warmup lowered initial 4K tok/s (7.76 vs 18.37) before stabilizing at 8K--16K. Fusing dequantization directly inside FlashAttention kernels remains future work.
\item \textbf{\texttt{KVQuant-1\%-Sparse} tradeoffs:} On native-BF16 7B 8K \texttt{WikiText-2}, \texttt{PFv13} beats \texttt{KVQuant-1\%-Sparse} on 4-bit KL ($-$46.6\%, $p=1.21\times 10^{-5}$) and edges both 2-bit PPL (3.72 vs 3.77) and KL (0.120 vs 0.130, $p=0.476$, n.s.) with 8.5\%--15.3\% less RAM; on 4K 7B (2-bit) and 512-tok 1.5B, \texttt{KVQuant-1\%-Sparse} spends +15.4\%--+19.4\% extra RAM on irregular FP16 CSR outliers for lower 4K KL (n.s.) and lower 1.5B PPL. The 107.8$\times$ MLX Metal speedup compares against \texttt{KVQuant-1\%-Sparse}'s NumPy CPU reference, not a fused CUDA/Metal CSR kernel.
\item \textbf{1-bit regime reversal:} At 16$\times$ (1-bit) on 1.5B, uncentered \texttt{PolarQuant*} achieved lower \texttt{WikiText-2} KL/PPL than PinForge (1.398 vs 1.701); closing this gap by reallocating the 2 B/head/ch $\mu_K$ overhead remains open.
\end{itemize}

\section{Reproducibility, Cryptographic Provenance, and Broader Impact}

\textbf{Reproducibility and Compute Disclosure.} All source code, PyTorch/Triton/MLX kernels, \texttt{PinForgeKVCache}, live indexing tools, the end-to-end 7B Colab notebook, deterministic seeds, and sealed benchmark receipts are published under the MIT license at \url{https://github.com/Dicoangelo/pinforge}, installable from PyPI via \texttt{pip install pinforge-qec} (v1.6.0, exposing \texttt{import pinforge} and the \texttt{pinforge} CLI; \url{https://pypi.org/project/pinforge-qec/}), and permanently archived on Zenodo under Concept DOI \texttt{10.5281/zenodo.25546558} (\url{https://doi.org/10.5281/zenodo.25546558}; v1.6.0 DOI \texttt{10.5281/zenodo.25626403}). Experiments ran on three disclosed hardware environments: Apple Silicon M1 Pro (MPS/MLX, PyTorch FP16), Google Colab NVIDIA Tesla T4 (14.6 GB VRAM, compute 7.5, PyTorch 2.14.1+cu130, \texttt{transformers 5.x}), and NVIDIA A100-SXM4-40GB (39.5 GB VRAM, compute 8.0, native BF16). Every sealed JSON receipt verifies offline via \texttt{pinforge verify-ledger <receipt.json>} (pure-stdlib RFC 8032 Ed25519 + RFC 6962 SHA-256 Merkle root; \texttt{pqc\_reserved\_alg: "ML-DSA-65"} fields are null placeholders only). Table~\ref{tab:kv_provenance} lists exact digests for all six KV/vector receipts.

\textbf{Broader Impact and Ethics.} Lowering KV-cache memory capacity and HBM traffic reduces hardware cost and serving energy for long-context inference on both consumer and datacenter GPUs. All language benchmarks use public \texttt{WikiText-2} test prose and synthetic passkey/\texttt{RULER} prompts with published SHA-256 hashes; no personally identifiable or private user data appears in any receipt or public repository, and the local \texttt{.pfidx} retrieval archive remains excluded from version control with \texttt{0o600} permissions.

\FloatBarrier

\end{document}